%% file: samplepaper.tex
\documentclass[runningheads]{llncs}

\usepackage[T1]{fontenc}
\usepackage{newtxtext}

\usepackage[table]{xcolor}
\definecolor{lightgreen}{rgb}{0.88,1,0.88}
\definecolor{lightblue}{rgb}{0.87,0.94,1.0}
\definecolor{lightpurple}{RGB}{240,235,252}

\usepackage{graphicx}
\usepackage{multirow}
\usepackage{booktabs}

\usepackage{amsmath}
\usepackage{amssymb}
\usepackage[varvw]{newtxmath}
\usepackage{bm}

\usepackage{caption} 
\usepackage{algorithm}
\usepackage{algorithmic}

\usepackage{orcidlink}
\renewcommand{\orcidID}[1]{\orcidlink{#1}}

\newcommand{\highlightrow}{\rowcolor{lightblue}\cellcolor{white}}

\usepackage[
    paperwidth=155mm,
    paperheight=235mm,
    textwidth=122mm,
    textheight=193mm,
    left=16.5mm,
    right=16.5mm,
    top=19mm,
    bottom=23mm
]{geometry}
\begin{document}
%

\title{Multimodal Temporal Alignment \\ for Video In-Context Learning}
\titlerunning{Multimodal Temporal Alignment for Video ICL}

\author{
Yuan Sheng\inst{1}\orcidID{0009-0000-9127-7934}
\and
Huixia Ben\inst{2}\orcidID{0000-0001-7946-8199}
\and
Shuo Wang\inst{1}\orcidID{0000-0002-4881-9344}\thanks{Corresponding author: Shuo Wang.}
}

\authorrunning{Y. Sheng et al.}

\institute{
University of Science and Technology of China, China
\and
School of Safety Science and Engineering, Anhui University of Science and Technology, China
}
%
%
%
\maketitle              
\begin{abstract}
Video in-context learning (ICL) enables training-free adaptation of frozen Video-LLMs, but its performance heavily depends on selecting informative demonstrations under a limited context budget. Existing methods typically rely on fixed multimodal fusion and global video similarity, failing to account for query-dependent modality reliability and fine-grained temporal alignment of localized events. We propose \textbf{MTA} (\textbf{M}ultimodal \textbf{T}emporal \textbf{A}lignment), a two-stage demonstration selection framework for video ICL. The coarse stage adaptively combines text and global video similarities using the entropy of text similarity distributions to estimate language discriminativeness. The fine stage reranks candidates with segment-level sparse matching and drop-tolerant temporal alignment, capturing both localized evidence and event order. The selected demonstrations are then used for a single generation with a frozen Video-LLM, without iterative prompting. Experiments on seven diverse video benchmarks spanning specialized domains and task regimes demonstrate the effectiveness and generality of our approach, improving accuracy by up to 21\% over the zero-shot baseline.

\end{abstract}

\input{1_intro}

\input{2_related}

\section{Method}



\begin{figure}[t]
    \centering
    \includegraphics[width=\textwidth]{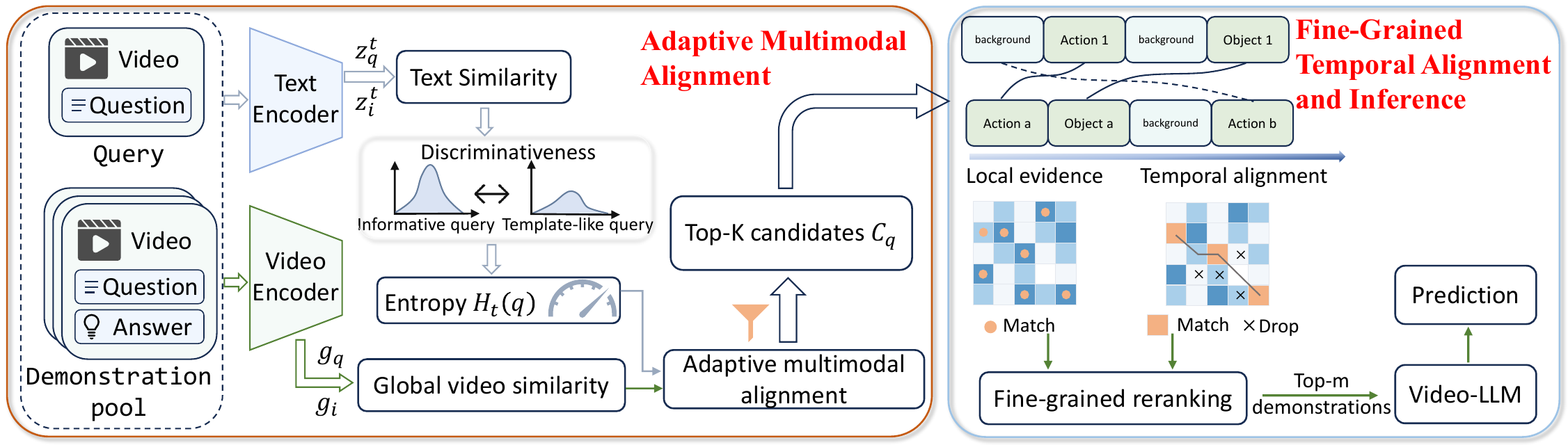}
    \caption{Overview of MTA.}
    \vspace{-0.8cm}
    \label{fig:overall}
\end{figure}

Our method adopts a coarse-to-fine alignment framework, as illustrated in Fig.~\ref{fig:overall}. It first identifies relevant candidates through query-adaptive multimodal matching, and then reranks them using fine-grained temporal alignment. The selected examples are used for a single-pass Video-LLM inference.
\subsection{Preliminary}
\label{sec:problem}

Let
\begin{equation}
    \bm{\mathcal{P}}
    =
    \left\{
        \bm{e_i}=(v_i,t_i,a_i)
    \right\}_{i=1}^{N}
\end{equation}
denote a task-specific demonstration pool, where $v_i$, $t_i$, and
$a_i$ represent the video, textual question or instruction, and
ground-truth answer of the $i$-th demonstration, respectively. Given a
test query $x_q=(v_q,t_q)$, our objective is to select \(m\) demonstrations from $\bm{\mathcal{P}}$ to form an ordered demonstration set $\bm{\mathcal{S}}_q$, 
where $m$ is determined by the context capacity of the Video-LLM. The final prediction is generated once:
\begin{equation}
    \hat{a}_q
    =    \operatorname{Video\text{-}LLM}\left(x_q;\bm{\mathcal{S}}_q\right).
    \label{eq:single_pass_inference}
\end{equation}

We use frozen text and video encoders to obtain fixed-dimensional representations of the textual and visual inputs. We denote the text embeddings of demonstration \(i\) and the query by \(\bm{u_i^t}\) and \(\bm{u_q^t}\), and their global video embeddings by \(\bm{g_i}\) and \(\bm{g_q}\), respectively. 

To preserve finer temporal evidence for subsequent reranking, we additionally construct segment-level video representations. For each video $v$ of duration $d$ seconds, we set $L=\max(4,\lceil d/\Delta\rceil)$, where $\Delta = 20\,\mathrm{s}$ denotes the target temporal granularity, and partition the video into $L$ equal-duration temporal segments. The minimum of four segments ensures sufficient temporal resolution for short videos.
We uniformly sample $F$ frames per segment. 

Let \(\bar{\boldsymbol{z}}_{\ell}\) denote the average of the normalized frame features sampled from the \(\ell\)-th segment. We construct  segment-level video representations as
\begin{equation}
\boldsymbol{z}_{\ell}^{v}=\frac{\bar{\boldsymbol{z}}_{\ell}}{\|\bar{\boldsymbol{z}}_{\ell}\|_2}, \qquad \ell=1,\ldots,L.
\end{equation}
The segment features are stacked in temporal order to form
\begin{equation}
\mathbf{Z}=[\boldsymbol{z}_{1}^{v},\ldots,\boldsymbol{z}_{L}^{v}].
\end{equation}

Applying the same representation procedure to a demonstration video \(v_i\) yields its segment sequence $\mathbf{Z}_i$, and sequence length \(L_i\), while applying it to the query video \(v_q\) yields $\mathbf{Z}_q$, and \(L_q\).

\subsection{Adaptive Multimodal Alignment for Coarse Retrieval}
\label{sec:coarse_retrieval}

The coarse stage aims to remove clearly irrelevant examples from the
full database at low computational cost. For query $q$ and
demonstration $e_i$, we first compute question similarity and global
video similarity:
\begin{equation}
    s^{t}_{qi}
    =
    \cos\left(\mathbf{u}^{t}_{q}, \mathbf{u}^{t}_{i}\right),
    \quad
    s^{g}_{qi}
    =
    \cos\left(\mathbf{g}_{q}, \mathbf{g}_{i}\right).
    \label{eq:coarse_similarities}
\end{equation}
A fixed coefficient between these two scores is unsuitable across
different task formats. In classification tasks, the question may be
identical for every sample and therefore provides no information for
distinguishing demonstrations. In contrast, the question in video QA
often specifies the queried action, object, temporal relation, or event.

\noindent\textbf{Text discriminativeness.}
We estimate the usefulness of the question from the concentration of
its similarity distribution over the demonstration pool. We first
convert the text similarities into a probability distribution:
\begin{equation}
    p^{t}_{qi}
    =
    \frac{
        \exp\left(s^{t}_{qi}/\tau_t\right)
    }{
        \sum_{j=1}^{N}
        \exp\left(s^{t}_{qj}/\tau_t\right)
    },
    \label{eq:text_distribution}
\end{equation}
where $\tau_t>0$ is a temperature parameter. We then compute the
normalized entropy
\begin{equation}
    H_t(q)
    =
    -
    \frac{1}{\log N}
    \sum_{i=1}^{N}
    p^{t}_{qi}\log p^{t}_{qi},
    \qquad
    H_t(q)\in[0,1].
    \label{eq:text_entropy}
\end{equation}
A high entropy indicates that the query question assigns similar scores
to most demonstrations and is therefore weakly discriminative. A low
entropy indicates that only a small subset of examples is semantically
related to the query.

When all demonstration questions are identical, the text similarities
become approximately constant. Consequently,
$p^{t}_{qi}\approx 1/N$ and $H_t(q)\approx 1$. Conversely, diverse QA
questions typically produce a more concentrated distribution and a
smaller entropy.

\paragraph{Adaptive modality coefficient.}
We convert the normalized text entropy into a query-specific
text discriminativeness coefficient:
\begin{equation}
h_t(q) = 1 - H_t(q), \qquad h_t(q) \in [0,1].
\label{eq:text_coeff}
\end{equation}
A larger $h_t(q)$ indicates that the query text provides a more
discriminative retrieval signal.

Before fusion, we independently apply query-wise min--max
normalization to the text and global video similarities:
\begin{equation}
\mathcal{N}_q(s_{qi})
=
\frac{s_{qi}-\min_j s_{qj}}
{\max_j s_{qj}-\min_j s_{qj}+\epsilon},
\qquad
s \in \{s^t,s^g\},
\label{eq:minmax_norm}
\end{equation}
where $\epsilon$ is a small constant for numerical stability.
The coarse relevance score is then defined as
\begin{equation}
R(q,\bm{e_i})
=
\mathcal{N}_q(s^g_{qi})
+
h_t(q)\,\mathcal{N}_q(s^t_{qi}).
\label{eq:coarse_relevance}
\end{equation}
This formulation uses global visual similarity as the retrieval
anchor and introduces text as a query-dependent refinement.
When the query text is weakly discriminative,
$h_t(q)$ approaches zero and retrieval naturally falls back to
global visual similarity; otherwise, textual similarity contributes
in proportion to its discriminative value. Since $h_t(q)\leq 1$,
the textual term receives no larger explicit weight than the visual anchor.

We retain the top-$K$ demonstrations according to the coarse relevance:
\begin{equation}
    \mathbf{K}_q
    =
    \underset{\bm{e_i}\in\mathcal{P}}{\operatorname{TopK}}
    \left[
        R(q,\bm{e_i})
    \right],
    \label{eq:candidate_retrieval}
\end{equation}
where $K$ is larger than the final in-context budget $m$. This stage is intentionally based only on compact global
features, allowing the full demonstration database to be searched
efficiently.

\subsection{Fine-Grained Temporal Alignment and Inference}
\label{sec:reranking}

Global representations provide efficient retrieval but may suppress
short discriminative events. We therefore rerank candidates in
$\mathbf{K}_q$ using two complementary segment-level similarities:
sparse bidirectional matching and order-aware temporal alignment.

\noindent\textbf{Sparse bidirectional segment matching.}
Given the query and candidate segment sequences
$\mathbf{Z}_q$ and $\mathbf{Z}_i$, we construct their pairwise cosine
similarity matrix
\begin{equation}
    \mathbf{A}_{qi}
    =
    \mathbf{Z}_q\mathbf{Z}_i^{\top}.
\end{equation}
For each segment, we retain its strongest correspondence in the other
video:
\begin{equation}
r^{q\rightarrow i}_{u}
=
\max_v [\mathbf{A}_{qi}]_{uv},
\quad
r^{i\rightarrow q}_{v}
=
\max_u [\mathbf{A}_{qi}]_{uv}.
\end{equation}
Since the target event may occupy only a small part of a video, averaging
all segment correspondences can be dominated by background content. We
instead average only the strongest proportion of matches:
\begin{equation}
\begin{split}
    s^{\mathrm{sp}}_{qi}
    =
    \frac{1}{2}
    \Big[
        &
        \operatorname{TopMean}_{\kappa}
        \left(
            \mathbf{r}^{q\rightarrow i}
        \right)+
        \operatorname{TopMean}_{\kappa}
        \left(
            \mathbf{r}^{i\rightarrow q}
        \right)
    \Big],
    \label{eq:sparse_matching}
\end{split}
\end{equation}
where $\operatorname{TopMean}_{\kappa}$ averages the largest
$\max(1,\lceil \kappa L\rceil)$ values of a length-$L$ vector. This score
is robust to irrelevant segments and temporal shifts, while the
bidirectional form reduces asymmetric partial matches.

\paragraph{\textbf{Order-aware temporal alignment.}}
Sparse matching captures local visual correspondence but ignores temporal
order. We therefore complement it with an exact two-sided hard Drop-DTW \cite{drop-dtw}
alignment. Unlike alignment methods that force every segment to participate,
Drop-DTW allows interspersed background or outlier segments to be discarded
from either video while preserving the temporal order of the retained
correspondences. The segment-level cosine cost matrix is
\begin{equation}
    [\mathbf{C}_{qi}]_{uv}
    =
    1-[\mathbf{A}_{qi}]_{uv}.
\end{equation}

Since untrimmed videos contain many non-informative segments, a segment is
aligned only when matching it is cheaper than skipping it. We use a single
drop cost $\delta_{qi}$, set to the $\rho$-quantile of the cost entries,
$\delta_{qi}=\mathrm{Quantile}_{\rho}\left\{[\mathbf{C}_{qi}]_{uv}\right\}$, so that
only the strongest $\rho$ fraction of segment pairs is preferred over dropping.
Let $D(u,v)$ be the minimal cost of aligning the prefixes $\mathbf{Z}_q^{1:u}$ and
$\mathbf{Z}_i^{1:v}$. At each step the alignment either matches the two current
segments or drops one of them:
\begin{equation}
D(u,v)=\min
\begin{cases}
D(u\!-\!1,v\!-\!1)+[\mathbf{C}_{qi}]_{uv}, & \text{(match)}\\[2pt]
D(u\!-\!1,v)+\delta_{qi},        & \text{(drop } \mathbf{Z}_q\text{ segment)}\\[2pt]
D(u,v\!-\!1)+\delta_{qi},        & \text{(drop } \mathbf{Z}_i\text{ segment)}
\end{cases}
\label{eq:drop}
\end{equation}
with $D(0,0)=0$ and the first row and column accumulating drop costs. The
Drop-DTW alignment cost is $d_{qi}=D(L_q,L_i)$.

We normalize the alignment cost by the mean sequence length and negate it so
that a better temporal alignment receives a higher score:
\begin{equation}
s^{\mathrm{tmp}}_{qi}
=
-\frac{d_{qi}}
{\max\left((L_q+L_i)/2,\,1\right)}.
\label{eq:temporal_score}
\end{equation}
This length normalization makes alignment scores more comparable across videos
of different durations, while avoiding an additional similarity-scale
hyperparameter.

The final reranking score combines the two complementary signals:
\begin{equation}
F(q,\bm{e_i})
=
\frac{1}{2}
\mathcal{N}_{\mathbf{K}_q}\!\left(s^{\mathrm{sp}}_{qi}\right)
+
\frac{1}{2}
\mathcal{N}_{\mathbf{K}_q}\!\left(s^{\mathrm{tmp}}_{qi}\right),
\label{eq:reranking_score}
\end{equation}
where normalization is performed within the coarse candidate set
$\mathbf{K}_q$. The sparse score captures localized event correspondence,
while the temporal score favors candidates with compatible event ordering.


\paragraph{\textbf{Demonstration Selection and Inference.}}
\label{sec:single_pass}

We rank the candidates according to
Eq.~\eqref{eq:reranking_score} and directly select the top-$m$
demonstrations:
\begin{equation}
    \mathcal{S}_q
    =
    \underset{\bm{e_i}\in\mathbf{K}_q}{\operatorname{Top}m}
    \left[
        F(q,\bm{e_i})
    \right].
    \label{eq:final_selection}
\end{equation}
The selected video--question--answer demonstrations are concatenated
with the test query and passed to the video LLM through the single
generation in Eq.~\eqref{eq:single_pass_inference}.

The coarse-to-fine design enables efficient retrieval without sacrificing fine-grained ranking. Compact text and global video features first reduce the full demonstration pool to a small candidate set, after which segment-level matching and temporal alignment are performed only on the retained candidates.

\input{4_Experiment}

\section{Acknowledgments}
This work was supported by the National Natural Science Foundation of China under Grant 62576330, the Natural Science Foundation of Anhui Province under Grant 2508085MF143, and the Scientific Research Foundation for High-Level Talents of Anhui University of Science and Technology under Grant 2025yjrc0022.

\bibliographystyle{splncs04}
\bibliography{mybibliography}




\end{document}

%% file: 1_intro.tex
\section{Introduction}
Video large language models are rapidly becoming general interfaces for describing, locating, and reasoning about events in video \cite{mvbench,apollo}. Despite strong aggregate performance, a frozen model still degrades when it meets a new activity domain, unfamiliar visual conventions, or a task-specific answer vocabulary that was rare during instruction tuning \cite{mmvu,outof}. Retraining the model for every incoming domain is feasible \cite{efficient}, yet its optimization, storage, and maintenance costs are poorly matched to rapidly changing applications. Video in-context learning (video ICL) offers a training-free alternative: given a query and a pool of solved video examples, a frozen model infers the target task from a few demonstrations without updating its parameters.
\begin{figure}[ht]
    \centering
    \includegraphics[width=0.7\textwidth]{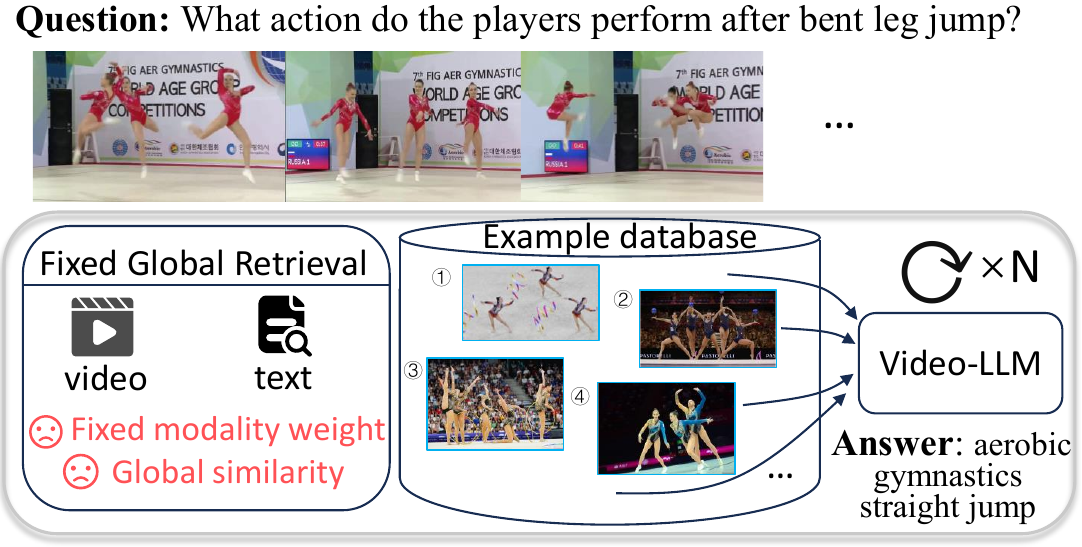}
    \caption{Typical pipeline and limitations of prior video ICL methods.}
    \label{fig:VS}
    \vspace{-0.8cm}
\end{figure}

Unlike text or image examples, video demonstrations are highly context-intensive, so only a few can be included in a prompt \cite{videoicl}. This makes demonstration selection a central challenge for video ICL: the selected examples must align with the query in both multimodal semantics and temporal event structure. The importance of temporal dynamics and contextual dependencies is also evident in sign language translation~\cite{wang2018connectionist} and efficient video recognition through spatio-temporal collaboration~\cite{hao2022spatio} and context-correlation attention~\cite{hao2022attention}.
As illustrated in Fig. \ref{fig:VS}, existing video ICL typically relies on fixed multimodal weights and global similarity, overlooking two properties of video queries. First, the relative reliability of language and vision is task dependent: a question may precisely identify the event of interest, whereas closed-set prompts are often repetitive across examples, so a fixed language--vision weight risks overemphasizing an uninformative modality. Second, video evidence is temporally sparse and order sensitive, yet global clip embeddings dilute these localized signals and cannot represent temporal correspondence \cite{provoking,tacs,lagsbehind,mdp}. Confidence-triggered iterative prompting only partially mitigates this, as it requires repeated generations and unreliable confidence estimates under distribution shift \cite{videoicl}.

To address these limitations, we seek to align each multimodal query with informative in-context examples along two complementary dimensions: multimodal relevance and fine-grained temporal structure. Based on this perspective, we introduce Multimodal Temporal Alignment (MTA), 
a training-free, two-stage framework for single-pass video ICL. The coarse stage performs information-adaptive multimodal retrieval over the full demonstration pool by fusing question similarity with global video similarity. Instead of a task-independent fusion weight, it estimates the information content of the query text from the entropy of its similarity distribution and adapts the language--vision balance on a per-query basis: a distinctive question is granted greater influence, whereas repetitive or template-like text is naturally suppressed. This produces a compact candidate set that better reflects the discriminative value of each query.

The fine stage performs fine-grained temporal alignment on the retained candidates. It combines sparse bidirectional matching with drop-tolerant dynamic-programming alignment. The former emphasizes strong localized correspondences while suppressing background, whereas the latter preserves temporal structure and allows irrelevant segments to be skipped. The resulting ranking favors demonstrations that match both event content and temporal order. The top-ranked demonstrations are then included in the prompt for a single generation, avoiding iterative prompt exploration and additional model optimization.

Our main contributions are:
\begin{itemize}
    \item We introduce query-adaptive multimodal relevance matching, using text discriminativeness to dynamically regulate the contribution of textual evidence alongside global visual similarity.
    \item We propose fine-grained temporal event alignment that combines sparse segment matching with drop-tolerant sequence alignment to capture localized event correspondence and temporal order.
    \item Extensive experiments across seven diverse video benchmarks and three frozen Video-LLM backbones demonstrate consistent improvements, validating the effectiveness and generality of MTA for video ICL.
\end{itemize}

%% file: 2_related.tex
\section{Related Works}

\textbf{Out-of-Distribution Adaptation of Video LLMs. }
Recent video large language models (Video LLMs) have achieved strong performance on general video question answering, captioning, and temporal reasoning \cite{mmvu}. Nevertheless, their robustness degrades on specialized or distribution-shifted videos whose visual patterns, action vocabularies, and answer spaces are underrepresented during pre-training \cite{shifts,outof}. Updating model parameters through full fine-tuning or parameter-efficient adaptation \cite{efficient} can improve target-domain performance, but it requires additional optimization for each new domain. In-context learning (ICL) instead adapts a frozen model by placing labeled demonstrations in the input, providing a training-free alternative for rapidly changing video domains. VideoICL \cite{videoicl} applies this paradigm to OOD video understanding through similarity-based retrieval and confidence-guided repeated inference. 

\textbf{Multimodal and Video In-Context Learning. }
Multimodal in-context learning adapts a model by interleaving visual inputs, instructions, and answers within the prompt. Recent work shifts from showing this capability to asking what models actually learn from context. TrueMICL \cite{truemcl} shows that standard benchmarks may reward textual pattern matching and introduces tasks requiring visual evidence. Xu et al. \cite{introspection} further find that modality contributions vary by task and that demonstrations can override pretrained semantic priors. Beyond ICL, Look Carefully~\cite{zhu2026look} selectively reinforces salient visual patches to suppress irrelevant evidence and mitigate hallucination in multimodal LLMs, highlighting the value of selective visual evidence use. However, video demonstrations \cite{osvi,videoin-context} are substantially more expensive than image-text examples and differ in duration, motion pattern, temporal structure, and token consumption. Consequently, only a few examples can usually be presented together, making performance highly dependent on their joint composition.

\textbf{Combination-aware Demonstration Selection. }
Conventional demonstration retrieval scores each candidate independently and selects the top-ranked neighbors. This point-wise formulation may choose individually relevant but mutually redundant examples, while overlooking combinations that provide complementary actions, temporal relations, labels, or decision boundaries. Recent work has begun to model dependencies among demonstrations. TACO \cite{taco} autoregressively configures multimodal ICL sequences using task-mapping signals. LSD \cite{lsd} formulates visual demonstration selection as sequential decision making and learns sets that balance relevance with output-space diversity. CIRCLES \cite{circles} retrieves counterfactual-style examples to reduce spurious visual correlations, while label-aware retrieval \cite{luo_2026_cvpr} demonstrates that prompt utility also depends on interactions between visual evidence and candidate labels. Related semantic selection has also been explored in few-shot learning: 4S~\cite{lu2023semantic} selects semantically related base categories to guide sample synthesis and supervision. Its selection operates over categories rather than in-context demonstrations.

\textbf{Query-conditioned Video Retrieval. }
Query-specific context learning and progressive localization~\cite{zhang2025video} construct language-conditioned multimodal contexts and progressively localize relevant video moments. While this work retrieves moments matching a language query, MTA ranks video demonstrations using query-adaptive multimodal relevance and temporal correspondence before a single frozen-model generation.



%% file: 4_Experiment.tex
\section{Experiments}
We evaluate MTA on seven diverse video benchmarks spanning driving activities, aerial surveillance, public safety, professional sports, surgical procedures, industrial and marine environments.
\subsection{Experiment setup}

\textbf{Datasets.} Drive\&Act~\cite{driveact_2019} contains multi-modal recordings of fine-grained in-vehicle driver activities. CapERA~\cite{capera} targets event understanding and captioning in aerial videos. UCF-Crime~\cite{ucf-crime} comprises long, untrimmed surveillance videos with 13 categories of real-world anomalies. Sports-QA~\cite{sports} is a large-scale VideoQA benchmark covering fine-grained motion and descriptive, temporal, causal, and counterfactual reasoning in professional sports. SurgPub-Video~\cite{surgpub} contains large-scale surgical videos across 11 specialties, requiring domain-specific procedural understanding and supporting video-level VQA. IndustryEQA~\cite{industryeqa} evaluates embodied VideoQA in safety-critical warehouse environments, covering safety, object, attribute, spatial, and temporal reasoning. MarineEVT~\cite{2026marineevt} provides a comprehensive multi-task benchmark for event-centric marine video understanding, covering reasoning dimensions from contextual grounding to causal inference.

\begin{table}[t]
\centering
\caption{Main results across six video understanding benchmarks.}
\label{tab:main}
\resizebox{\textwidth}{!}{
\begin{tabular}{c|lcccccc}
\toprule
\multicolumn{1}{c}{} & Methods & Drive\&Act & UCF-Crime & Sports-QA & SurgPub-Video & IndustryEQA & CapERA \\
\midrule
& Zero-shot & 34.8 & 38.2 & 26.1 & 46.9 & 31.5 & 0.232 \\
& Random & 30.9 & 39.0 & 26.8 & 38.8 & 27.9 & 0.215 \\
& SimRank & 43.4 & 46.3 & 41.8 & 58.2 & 39.3 & 0.243 \\
& VideoICL & 44.5 & 47.8 & 43.5 & 58.5 & 42.7 & 0.263 \\
\highlightrow & Ours & \textbf{47.3} & \textbf{49.9} & \textbf{47.1} & \textbf{61.6} & \textbf{44.1} & \textbf{0.298} \\
\highlightrow\multirow{-6}{*}{\rotatebox[origin=c]{90}{InternVL3.5-\textbf{8B}}} & $\Delta$ & $+12.5$ & $+11.7$ & $+21.0$ & $+14.7$ & $+12.6$ & $+0.066$ \\

\midrule
& Zero-shot & 35.9 & 47.3 & 28.6 & 45.2 & 33.0 & 0.226 \\
& Random & 38.1 & 46.5 & 30.2 & 44.6 & 32.9 & 0.235 \\
& SimRank & 39.7 & 51.5 & 40.8 & 55.6 & 41.5 & 0.249 \\
& VideoICL & 42.3 & 52.8 & 41.5 & 54.8 & 43.7 & 0.261 \\
\highlightrow & Ours & \textbf{45.6} & \textbf{53.9} & \textbf{44.9} & \textbf{59.1} & \textbf{45.3} & \textbf{0.287} \\
\highlightrow\multirow{-6}{*}{\rotatebox[origin=c]{90}{Qwen3.5-\textbf{4B}}} & $\Delta$ & $+9.7$ & $+6.6$ & $+16.3$ & $+13.9$ & $+12.3$ & $+0.061$ \\

\midrule
& Zero-shot & 40.4 & 48.8 & 43.7 & 55.0 & 39.9 & 0.277 \\
& Random & 39.2 & 43.5 & 45.1 & 54.2 & 42.8 & 0.281 \\
& SimRank & 50.8 & 58.9 & 56.7 & 63.1 & 51.9 & 0.298 \\
& VideoICL & 52.9 & 60.1 & 57.2 & 65.4 & 54.0 & 0.301 \\
\highlightrow & Ours & \textbf{54.8} & \textbf{61.2} & \textbf{63.1} & \textbf{68.5} & \textbf{57.3} & \textbf{0.339} \\
\highlightrow\multirow{-6}{*}{\rotatebox[origin=c]{90}{Qwen3.5-\textbf{27B}}} & $\Delta$ & $+14.4$ & $+12.4$ & $+19.4$ & $+13.5$ & $+17.4$ & $+0.062$ \\

\bottomrule
\end{tabular}
}
\vspace{-0.6cm}
\end{table}

\noindent\textbf{Implementation Details.}
We evaluate MTA on three frozen Video-LLMs of different families and scales:
InternVL3.5-8B \cite{internvl3.5}, Qwen3.5-4B, and Qwen3.5-27B \cite{qwen3.5}. 
We employ SentenceBERT~\cite{reimers2019sentence} and InternVideo2~\cite{wang2024internvideo2} as frozen text and video encoders, respectively.
For segment-level video representation, we uniformly sample $F=4$ frames from each segment. 
For retrieval, we set the temperature for text-entropy estimation to $\tau_t=0.1$, the retained proportion in sparse segment matching to $\kappa=0.4$, and the quantile for determining the Drop-DTW drop cost to $\rho=0.3$. We set the coarse candidate size $K=50$ and the in-context budget $m=6$. 
For Video-LLM inference, we separately sample 16 frames from each in-context demonstration video and 64 frames from the test query video.

\noindent\textbf{Baselines.} We compare against four training-free selection strategies
under the same frozen backbones:
(i) \emph{Zero-shot}, no demonstrations; (ii) \emph{Random}, $m$ demonstrations
sampled uniformly from $\bm{\mathcal{P}}$; 
(iii) \emph{SimRank}, top-$m$ retrieval based solely on video feature similarity; and (iv) \emph{VideoICL}, which retrieves demonstrations using fixed-weight global text--video similarity and performs confidence-guided iterative re-inference.
All experiments are run on a single NVIDIA A100 GPU.
Feature extraction is performed once and amortized across all queries.

\subsection{Results and Analysis}

\textbf{Overall Performance and Backbone Generalization.} 
Table~1 shows that \textbf{MTA} consistently outperforms all training-free baselines across the six primary benchmarks and all three frozen Video-LLMs. The gains persist across model families and scales. Compared with \textit{VideoICL}, \textbf{MTA} yields particularly clear improvements on Sports-QA ($+3.6\%$/ $+3.4\%$/ $+5.9\%$ across the three backbones) and SurgPub-Video ($+3.1\%$/ $+4.3\%$/ $+3.1\%$), while improving CapERA by $0.035$/ $0.026$/ $0.038$. Notably, these improvements are achieved with a single Video-LLM generation, whereas \textit{VideoICL} relies on confidence-guided iterative inference. The consistent advantage over \textit{SimRank} further indicates that global visual similarity alone is insufficient for selecting effective video demonstrations under a limited context budget.

\textbf{Generalization across Task Regimes.} 
The seven benchmarks cover complementary task regimes, including fine-grained action recognition (Drive\&Act), long untrimmed anomaly recognition (UCF-Crime), aerial video captioning (CapERA), question-conditioned sports, surgical, and industrial understanding (Sports-QA, SurgPub-Video, and IndustryEQA), and event-centric marine reasoning (MarineEVT). For classification and captioning, the textual input primarily specifies the task and provides limited instance-specific evidence, making visual relevance more critical for demonstration retrieval. In contrast, the VQA benchmarks provide sample-specific questions that constrain the relevant actions, procedures, objects, safety conditions, or temporal relations, making language a more informative retrieval signal. Meanwhile, UCF-Crime and MarineEVT contain sparse events, whereas Sports-QA, SurgPub-Video, and IndustryEQA require fine-grained motion, procedural, or temporal understanding. \textbf{MTA} remains effective across these substantially different regimes, consistent with its adaptive modality weighting and segment-level temporal reranking.

\begin{table*}[t]
\centering

\begin{minipage}[t]{0.55\textwidth}
\centering
\caption{Performance comparison across\\ different dimensions of MarineEVT.}
\label{tab:marineevt_dimensions}

\resizebox{\linewidth}{!}{
\begin{tabular}{c l c c c c c c}
\toprule
\multicolumn{1}{c}{}
& Methods
& SemR
& ConR
& SpaR
& TemR
& CasR
& Avg. \\
\midrule

& Zero-shot & 57.2 & 52.9 & 23.6 & 13.5 & 71.4 & 43.7 \\
& Random    & 53.8 & 50.1 & 21.9 & 15.2 & 67.5 & 41.7 \\
& SimRank   & 60.1 & 54.8 & 27.4 & 18.7 & 70.2 & 46.2 \\
& VideoICL  & 59.4 & 57.3 & 29.8 & 20.1 & 73.6 & 48.0 \\

\highlightrow
& Ours      & \textbf{63.0} & \textbf{57.6} & \textbf{31.4} & \textbf{22.8} & \textbf{76.2} & \textbf{50.2} \\

\highlightrow
\multirow{-6}{*}{
    \rotatebox[origin=c]{90}{Qwen3.5-\textbf{4B}}
}
& $\Delta$  & $+5.8$ & $+4.7$ & $+7.8$ & $+9.3$ & $+4.8$ & $+6.5$ \\

\bottomrule
\end{tabular}
}
\end{minipage}
\hfill
\begin{minipage}[t]{0.44\textwidth}
\centering
\caption{Ablation on the entropy-adaptive coarse fusion.}
\label{tab:abl_fusion}
\begin{tabular}{lcccc}
\toprule
Type & Crime & Sports & Surg & Ind \\
\midrule
Video-only        & 52.7 & 42.1 & 57.9 & 43.4 \\
Text-only         & 51.0 & 43.3 & 56.8 & 43.9 \\
Fixed fusion      & 53.1 & 43.6 & 58.2 & 44.2 \\
\rowcolor{lightblue}
\textbf{Adaptive}  & \textbf{53.9} & \textbf{44.9} & \textbf{59.1} & \textbf{45.3} \\
\bottomrule
\end{tabular}

\end{minipage}
\end{table*}

\textbf{Fine-Grained Reasoning on MarineEVT.}
Table~2 further evaluates \textbf{MTA} with Qwen3.5-4B on MarineEVT, where informative events are sparse and unevenly distributed and questions span multiple reasoning dimensions. MTA achieves the best average accuracy of $50.2\%$, outperforming \textit{VideoICL} by $2.2\%$ and \textit{SimRank} by $4\%$. Moreover, MTA consistently achieves the best performance across all five reasoning dimensions. Compared with \textit{VideoICL}, it improves semantic, contextual, spatial, temporal, and causal reasoning by $3.6\%$, $0.3\%$, $1.6\%$, $2.7\%$, and $2.6\%$, respectively. The larger gains on semantic, temporal, and causal reasoning are consistent with the design of the fine-grained reranker: sparse segment matching emphasizes localized event evidence, while temporal alignment favors demonstrations with compatible event structures. These results suggest that \textbf{MTA} is particularly effective for questions that require identifying informative events and reasoning over their temporal or causal relationships, while also maintaining competitive gains across the remaining reasoning dimensions.

\begin{figure}[t]
    \centering
    \includegraphics[width=0.75\textwidth]{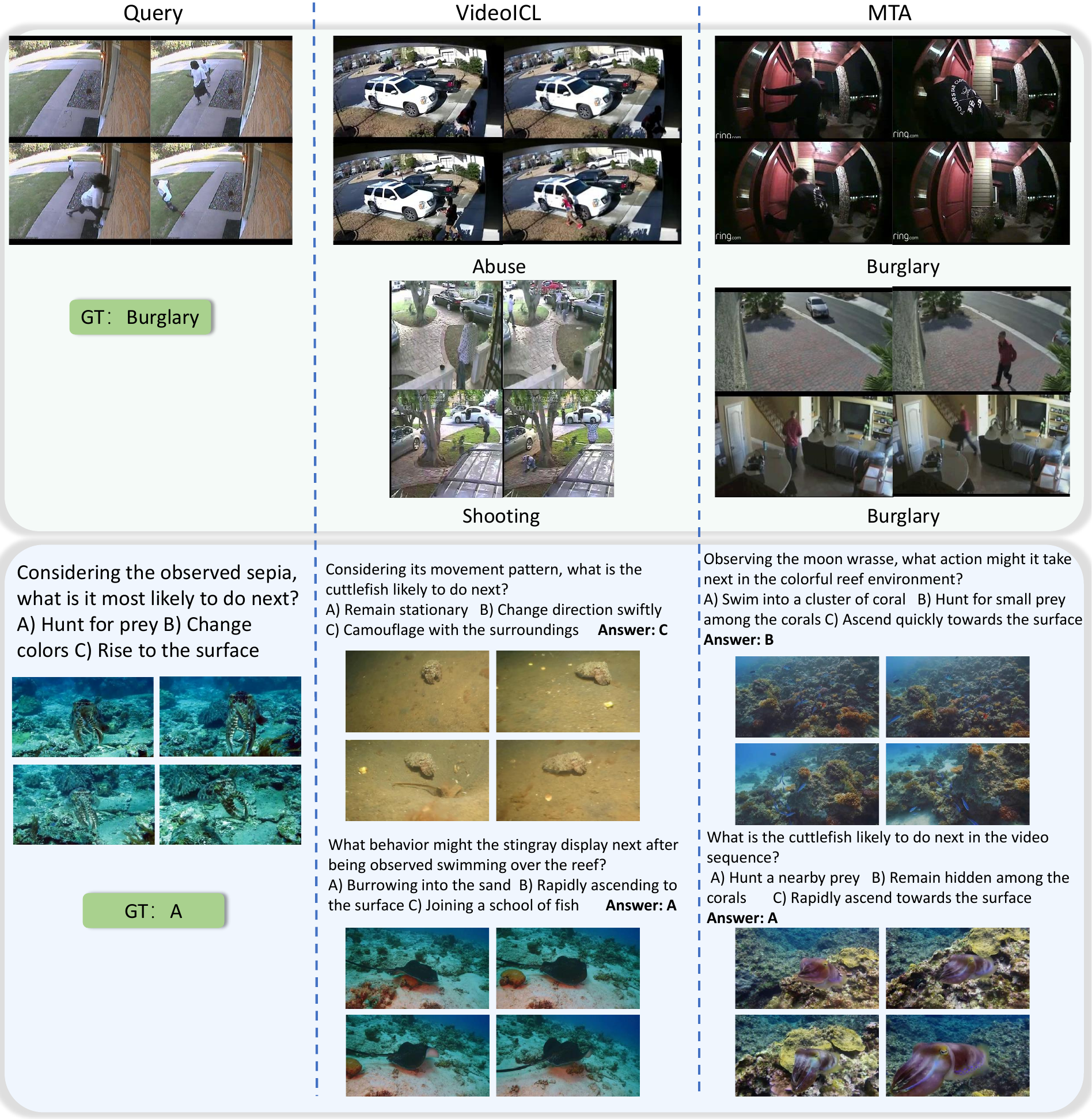}
    \caption{Qualitative comparison of demonstration selection by VideoICL and MTA.}
    \label{fig:ex}
    \vspace{-0.8cm}
\end{figure}

\textbf{Qualitative Analysis.} 
Fig.~\ref{fig:ex} provides a qualitative comparison of the demonstrations retrieved by VideoICL and MTA. In the UCF-Crime example, the query depicts a burglary, while VideoICL retrieves clips labeled as abuse and shooting, indicating that global multimodal similarity can favor visually related but semantically mismatched events. MTA instead selects burglary demonstrations with more consistent local evidence. A similar pattern appears on MarineEVT: for a query asking about the sepia’s likely next action, MTA retrieves examples whose questions and video dynamics are more closely aligned with prey-hunting behavior, whereas VideoICL includes behaviorally less relevant demonstrations. These cases illustrate the benefit of combining adaptive multimodal retrieval with fine-grained temporal alignment.

\subsection{Ablation Study}

We ablate each component of MTA on four representative benchmarks that span sparse-event anomaly recognition (UCF-Crime) and question-conditioned sports, surgical, and industrial understanding (Sports-QA, SurgPub-Video, IndustryEQA). All ablations use the frozen Qwen3.5-4B backbone with the default configuration.

\noindent\textbf{Effect of Entropy-Adaptive Fusion.}
We first isolate the coarse-stage fusion while retaining the full reranker. Table~\ref{tab:abl_fusion} compares video-only similarity, text-only similarity, a fixed equal-weight fusion, and our entropy-adaptive coefficient. Video-only retrieval is competitive on UCF-Crime, where templated questions carry little instance-specific signal, but degrades on the VQA benchmarks whose questions constrain the relevant events. Text-only retrieval shows the opposite pattern, even falling below purely visual matching on UCF-Crime. A fixed fusion partially reconciles the two modalities yet cannot adapt to per-query text reliability. Our entropy-guided coefficient consistently attains the best accuracy across all four regimes, confirming that modulating the language contribution by question discriminativeness is more effective than any static weighting.

\noindent\textbf{Effect of Segment-Level Reranking.}
We next fix the adaptive coarse retrieval and vary the fine stage. Table~\ref{tab:abl_rerank} reports coarse-only selection, sparse bidirectional matching alone, order-aware Drop-DTW alignment alone, and their combination. Removing the reranker entirely yields the weakest results, confirming that compact global features suppress short discriminative events. Sparse matching brings the largest gain on UCF-Crime, where decisive evidence occupies only a few segments, whereas temporal alignment contributes most on Sports-QA and SurgPub-Video, whose answers depend on event ordering and procedural structure. The two signals are complementary: combining localized correspondence with drop-tolerant temporal alignment produces the best accuracy on every benchmark, supporting our design of ranking candidates by both event content and event order under a strict token budget.
\begin{table*}[t]
\centering

\begin{minipage}[t]{0.53\textwidth}
\centering
\captionof{table}{Ablation on the segment-level\\ reranking components.}
\label{tab:abl_rerank}

\resizebox{\linewidth}{!}{%
\begin{tabular}{lcccc}
\hline
Reranking & Crime & Sports & Surg & Ind \\
\hline
Coarse only
    & 52.4 & 43.0 & 57.3 & 43.6 \\
+ Sparse matching
    & 53.4 & 43.7 & 58.0 & 44.5 \\
+ Temporal alignment
    & 52.9 & 44.3 & 58.6 & 44.0 \\
\rowcolor{lightblue}
Full (Ours)
    & \textbf{53.9} & \textbf{44.9} & \textbf{59.1} & \textbf{45.3} \\
\hline
\end{tabular}%
}
\end{minipage}
\hfill
\begin{minipage}[t]{0.44\textwidth}
\centering
\captionof{table}{Hyperparameter\\ sensitivity of MTA.}
\label{tab:abl_hyper}

\resizebox{\linewidth}{!}{%
\begin{tabular}{cc cc cc cc}
\hline
\multicolumn{2}{c}{$\tau_t$} &
\multicolumn{2}{c}{$\kappa$} &
\multicolumn{2}{c}{$\rho$} &
\multicolumn{2}{c}{$m$} \\
\cmidrule(lr){1-2}
\cmidrule(lr){3-4}
\cmidrule(lr){5-6}
\cmidrule(lr){7-8}
Value & Avg. & Value & Avg. & Value & Avg. & Value & Avg. \\
\hline
0.05
    & 50.1 & 0.2
    & 50.0 & 0.1
    & 50.1 & 2
    & 48.9 \\
\underline{0.1}
    & \textbf{50.8} & \underline{0.4}
    & \textbf{50.8} & \underline{0.3}
    & \textbf{50.8} & 4
    & 50.2 \\
0.2
    & 50.4 & 0.6
    & 50.5 & 0.5
    & 50.3 & \underline{6}
    & \textbf{50.8} \\
0.5
    & 49.9 & 0.8
    & 49.7 & --
    & -- & 8
    & 50.6 \\
\hline
\end{tabular}%
}
\end{minipage}
\end{table*}

\noindent\textbf{Sensitivity to Hyperparameters.}
Finally, we study key hyperparameters of MTA, reporting the mean accuracy over the four benchmarks in Table~\ref{tab:abl_hyper}. The text-entropy temperature $\tau_t$ controls the sharpness of the similarity distribution: too small a value over-weights the text, while too large a value suppresses it, and $\tau_t=0.1$ gives the best balance. Varying the sparse retention ratio $\kappa$, the Drop-DTW drop quantile $\rho$, and the in-context budget $m$ produces only small fluctuations around the default setting, indicating that MTA is robust rather than finely tuned. A very small $\kappa$ discards useful correspondences, while a large $\kappa$ reintroduces background noise; similarly, an extreme drop quantile either forces spurious matches or discards informative segments. Accuracy saturates at $m=6$, beyond which additional demonstrations exceed the effective context capacity and yield no further benefit. These trends are consistent across benchmarks and motivate our default choice of $\tau_t=0.1$, $\kappa=0.4$, $\rho=0.3$, and $m=6$.



\section{Conclusion}
We presented MTA, a training-free framework that casts demonstration retrieval for video in-context learning as a problem of multimodal temporal alignment under a limited context budget. MTA first performs entropy-guided adaptive coarse retrieval, balancing question and global video similarity according to the discriminative value of each query, and then reranks the retained candidates with sparse bidirectional segment matching and drop-tolerant temporal alignment to capture both localized evidence and event order. The selected demonstrations are provided to a frozen Video-LLM for a single generation, without model optimization or confidence-guided iterative prompting. Across seven diverse benchmarks and three Video-LLM backbones, MTA consistently outperforms training-free retrieval baselines, and our ablations confirm that both adaptive modality fusion and segment-level temporal reranking are essential. 

%% file: mybibliography.bib
@InProceedings{Apollo,
    author    = {Zohar, Orr and Wang, Xiaohan and Dubois, Yann and Mehta, Nikhil and Xiao, Tong and Hansen-Estruch, Philippe and Yu, Licheng and Wang, Xiaofang and Juefei-Xu, Felix and Zhang, Ning and Yeung-Levy, Serena and Xia, Xide},
    title     = {Apollo:  An Exploration of Video Understanding in Large Multimodal Models},
    booktitle = {{CVPR}},
    month     = {June},
    year      = {2025},
    pages     = {18891-18901}
}

@InProceedings{MVBench,
    author    = {Li, Kunchang and Wang, Yali and He, Yinan and Li, Yizhuo and Wang, Yi and Liu, Yi and Wang, Zun and Xu, Jilan and Chen, Guo and Luo, Ping and Wang, Limin and Qiao, Yu},
    title     = {MVBench: A Comprehensive Multi-modal Video Understanding Benchmark},
    booktitle = {{CVPR}},
    month     = {June},
    year      = {2024},
    pages     = {22195-22206}
}

@inproceedings{LagsBehind,
  title={Why Multimodal In-Context Learning Lags Behind? Unveiling the Inner Mechanisms and Bottlenecks},
  author={Wang, Yu and Li, Sharon},
  booktitle={{ACL}},
  pages={13670--13685},
  year={2026}
}

@InProceedings{TACS,
    author    = {Guo, Jingyu and Konuk, Emir and Strand, Fredrik and Matsoukas, Christos and Smith, Kevin},
    title     = {Learning What Helps: Task-Aligned Context Selection for Vision Tasks},
    booktitle = {{CVPR}},
    month     = {June},
    year      = {2026},
    pages     = {11632-11642}
}

@InProceedings{Provoking,
    author    = {Chen, Cheng and Zhai, Yunpeng and Zhao, Yifan and Gao, Jinyang and Ding, Bolin and Li, Jia},
    title     = {Provoking Multi-modal Few-Shot LVLM via Exploration-Exploitation In-Context Learning},
    booktitle = {{CVPR}},
    month     = {June},
    year      = {2025},
    pages     = {3826-3835}
}

@inproceedings{mdp,
  title={Mdp$^3$: a Training-Free Approach for List-Wise Frame Selection in Video-Llms},
  author={Sun, Hui and Lu, Shiyin and Wang, Huanyu and Chen, Qing-Guo and Xu, Zhao and Luo, Weihua and Zhang, Kaifu and Li, Ming},
  booktitle={{ICCV}},
  pages={24090--24101},
  year={2025},
  organization={IEEE}
}

@inproceedings{mmvu,
  title={Mmvu: Measuring expert-level multi-discipline video understanding},
  author={Zhao, Yilun and Zhang, Haowei and Xie, Lujing and Hu, Tongyan and Gan, Guo and Long, Yitao and Hu, Zhiyuan and Chen, Weiyuan and Li, Chuhan and Xu, Zhijian and others},
  booktitle={{CVPR}},
  pages={8475--8489},
  year={2025},
  organization={IEEE}
}

@inproceedings{outof,
  title={On the out-of-distribution generalization of large multimodal models},
  author={Zhang, Xingxuan and Li, Jiansheng and Chu, Wenjing and Xu, Renzhe and Yang, Yuqing and Guan, Shikai and Xu, Jiazheng and Jing, Liping and Cui, Peng and others},
  booktitle={{CVPR}},
  pages={10315--10326},
  year={2025}
}

@inproceedings{efficient,
  title={Efficient transfer learning for video-language foundation models},
  author={Chen, Haoxing and Huang, Zizheng and Hong, Yan and Wang, Yanshuo and Lyu, Zhongcai and Xu, Zhuoer and Lan, Jun and Gu, Zhangxuan},
  booktitle={{CVPR}},
  pages={29129--29138},
  year={2025},
  organization={IEEE}
}

@InProceedings{Shifts,
  title = 	 {Understanding Multimodal {LLM}s Under Distribution Shifts: An Information-Theoretic Approach},
  author =       {Oh, Changdae and Fang, Zhen and Im, Shawn and Du, Xuefeng and Li, Yixuan},
  booktitle = 	 {{ICML}},
  pages = 	 {46943--46970},
  year = 	 {2025},
  volume = 	 {267},
  publisher =    {PMLR}
}

@inproceedings{videoIn-context,
 author = {Zhang, Wentao and Guo, Junliang and He, Tianyu and Zhao, Li and Xu, Linli and Bian, Jiang},
 booktitle = {{ICLR}},
 pages = {94249--94269},
 title = {Video In-context Learning: Autoregressive Transformers are Zero-Shot Video Imitators},
 year = {2025}
}

@article{osvi,
  title={Osvi-wm: One-shot visual imitation for unseen tasks using world-model-guided trajectory generation},
  author={Goswami, Raktim and Krishnamurthy, Prashanth and LeCun, Yann and Khorrami, Farshad},
  journal={{NeurIPS}},
  volume={38},
  pages={54725--54745},
  year={2025}
}

@inproceedings{videoicl,
  title={Videoicl: Confidence-based iterative in-context learning for out-of-distribution video understanding},
  author={Kim, Kangsan and Park, Geon and Lee, Youngwan and Yeo, Woongyeong and Hwang, Sung Ju},
  booktitle={{CVPR}},
  pages={3295--3305},
  year={2025},
  organization={IEEE}
}

@inproceedings{trueMCL,
title={True Multimodal In-Context Learning Needs Attention to the Visual Context},
author={Shuo Chen and Jianzhe Liu and Zhen Han and Yan Xia and Daniel Cremers and Philip Torr and Volker Tresp and Jindong Gu},
booktitle={{COLM}},
year={2025},
url={https://openreview.net/forum?id=n4JdyBGu6T}
}

@inproceedings{introspection,
  title={From introspection to best practices: Principled analysis of demonstrations in multimodal in-context learning},
  author={Xu, Nan and Wang, Fei and Zhang, Sheng and Poon, Hoifung and Chen, Muhao},
  booktitle={{NAACL}},
  pages={3299--3324},
  year={2025}
}

@inproceedings{taco,
  title={Taco: Enhancing multimodal in-context learning via task mapping-guided sequence configuration},
  author={Li, Yanshu and Yang, Jianjiang and Yun, Tian and Feng, Pinyuan and Huang, Jinfa and Tang, Ruixiang},
  booktitle={{EMNLP}},
  pages={736--763},
  year={2025}
}

@InProceedings{Luo_2026_CVPR,
    author    = {Luo, Tianci and Pan, Haohao and Wang, Jinpeng and Lian, Niu and Chen, Xinrui and Chen, Bin and Xia, Shu-Tao and Yuan, Chun},
    title     = {Love Me, Love My Label: Rethinking the Role of Labels in Prompt Retrieval for Visual In-Context Learning},
    booktitle = {{CVPR}},
    month     = {June},
    year      = {2026},
    pages     = {38774-38783}
}

@InProceedings{LSD,
    author    = {Lee, Eugene and Lin, Yu-Chi and Diao, Jiajie},
    title     = {Learning to Select Visual In-Context Demonstrations},
    booktitle = {{CVPR Findings}},
    month     = {June},
    year      = {2026},
    pages     = {9455-9465}
}

@InProceedings{CIRCLES,
    author    = {Xiong, Guangzhi and Sinha, Sanchit and He, Zhenghao and Zhang, Aidong},
    title     = {Retrieving Counterfactuals Improves Visual In-Context Learning},
    booktitle = {{CVPR}},
    month     = {June},
    year      = {2026},
    pages     = {24352-24362}
}

@article{drop-dtw,
  title={Drop-dtw: Aligning common signal between sequences while dropping outliers},
  author={Dvornik, Mikita and Hadji, Isma and Derpanis, Konstantinos G and Garg, Animesh and Jepson, Allan},
  journal={{NeurIPS}},
  volume={34},
  pages={13782--13793},
  year={2021}
}

@inproceedings{driveact_2019,
  title={Drive\&act: A multi-modal dataset for fine-grained driver behavior recognition in autonomous vehicles},
  author={Martin, Manuel and Roitberg, Alina and Haurilet, Monica and Horne, Matthias and Rei{\ss}, Simon and Voit, Michael and Stiefelhagen, Rainer},
  booktitle={{ICCV}},
  pages={2801--2810},
  year={2019}
}

@article{capera,
  title={Capera: Captioning events in aerial videos},
  author={Bashmal, Laila and Bazi, Yakoub and Al Rahhal, Mohamad Mahmoud and Zuair, Mansour and Melgani, Farid},
  journal={{Remote Sens.}},
  volume={15},
  number={8},
  pages={2139},
  year={2023},
  publisher={MDPI}
}

@inproceedings{ucf-crime,
  title={Real-world anomaly detection in surveillance videos},
  author={Sultani, Waqas and Chen, Chen and Shah, Mubarak},
  booktitle={{CVPR}},
  pages={6479--6488},
  year={2018},
  organization={IEEE}
}

@article{sports,
  title={Sports-qa: A large-scale video question answering benchmark for complex and professional sports},
  author={Li, Haopeng and Deng, Andong and Liu, Jun and Rahmani, Hossein and Guo, Yulan and Schiele, Bernt and Bennamoun, Mohammed and Ke, Qiuhong},
  journal={{IJCV}},
  volume={134},
  number={5},
  pages={196},
  year={2026},
  publisher={Springer}
}

@inproceedings{surgpub,
  title={SurgPub-Video: A Comprehensive Surgical Video Framework for Enhanced Surgical Intelligence in Vision-Language Model},
  author={Li, Yaoqian and Yang, Xikai and Xu, Dunyuan and Yu, Yang and Zhao, Litao and Hu, Xiaowei and Li, Jinpeng and Heng, Pheng-Ann},
  booktitle={{AAAI}},
  volume={40},
  number={8},
  pages={6628--6635},
  year={2026}
}

@article{industryeqa,
  title={Industryeqa: Pushing the frontiers of embodied question answering in industrial scenarios},
  author={Li, Yifan and Chen, Yuhang and Dao, Anh and Li, Lichi and Cai, Zhongyi and Tan, Zhen and Chen, Tianlong and Kong, Yu},
  journal={{NeurIPS}},
  volume={38},
  year={2025}
}

@article{internvl3.5,
  title={Internvl3.5: Advancing open-source multimodal models in versatility, reasoning, and efficiency},
  author={Wang, Weiyun and Gao, Zhangwei and Gu, Lixin and Pu, Hengjun and Cui, Long and Wei, Xingguang and Liu, Zhaoyang and Jing, Linglin and Ye, Shenglong and Shao, Jie and others},
  journal={{arXiv:2508.18265}},
  year={2025}
}

@misc{qwen3.5,
    title  = {{Qwen3.5}: Towards Native Multimodal Agents},
    author = {{Qwen Team}},
    month  = {February},
    year   = {2026},
    url    = {https://qwen.ai/blog?id=qwen3.5}
}

@inproceedings{reimers2019sentence,
  title={Sentence-bert: Sentence embeddings using siamese bert-networks},
  author={Reimers, Nils and Gurevych, Iryna},
  booktitle={{EMNLP-IJCNLP}},
  pages={3982--3992},
  year={2019}
}

@inproceedings{wang2024internvideo2,
  title={Internvideo2: Scaling foundation models for multimodal video understanding},
  author={Wang, Yi and Li, Kunchang and Li, Xinhao and Yu, Jiashuo and He, Yinan and Chen, Guo and Pei, Baoqi and Zheng, Rongkun and Wang, Zun and Shi, Yansong and others},
  booktitle={{ECCV}},
  pages={396--416},
  year={2024},
  organization={Springer}
}

@inproceedings{2026marineevt,
  title={MarineEVT: Advancing Event-Centric Marine Video Understanding via Visual Tool Reasoning},
  author={To, Tuan-An and Wong, Yuk-Kwan and Vu, Tuan-Anh and Zheng, Ziqiang and Yeung, Sai-Kit},
  booktitle={{ECCV}},
  pages={263-283},
  year={2026}
}

@inproceedings{wang2018connectionist,
  title={Connectionist Temporal Fusion for Sign Language Translation},
  author={Wang, Shuo and Guo, Dan and Zhou, Wen gang and Zha, Zheng jun and Wang, Meng},
  booktitle={{ACM MM}},
  pages={1483--1491},
  year={2018}
}

@article{hao2022spatio,
  title={Spatio-temporal Collaborative Module for Efficient Action Recognition},
  author={Hao, Yanbin and Wang, Shuo and Tan, Yi and He, Xiangnan and Liu, Zhenguang and Wang, Meng},
  journal={{TIP}},
  volume={31},
  pages={7279--7291},
  year={2022},
  publisher={IEEE}
}

@article{hao2022attention,
  title={Attention in Attention: Modeling Context Correlation for Efficient Video Classification},
  author={Hao, Yanbin and Wang, Shuo and Cao, Pei and Gao, Xinjian and Xu, Tong and Wu, Jinmeng and He, Xiangnan},
  journal={{TCSVT}},
  volume={32},
  number={10},
  pages={7120--7132},
  year={2022},
  publisher={IEEE}
}

@inproceedings{lu2023semantic,
  title={Semantic-based Selection, Synthesis, and Supervision for Few-shot Learning},
  author={Lu, Jinda and Wang, Shuo and Zhang, Xinyu and Hao, Yanbin and He, Xiangnan},
  booktitle={{ACM MM}},
  pages={3569--3578},
  year={2023}
}

@article{zhang2025video,
  title={Video Corpus Moment Retrieval with Query-Specific Context Learning and Progressive Localization},
  author={Zhang, Long and Song, Peipei and Duan, Zhangling and Wang, Shuo and Chang, Xiaojun and Yang, Xun},
  journal={{TCSVT}},
  volume={35},
  number={6},
  pages={5659--5670},
  year={2025},
  publisher={IEEE}
}

@inproceedings{zhu2026look,
  title={Look Carefully: Adaptive Visual Reinforcements in Multimodal Large Language Models for Hallucination Mitigation},
  author={Zhu, Xingyu and Zhao, Kesen and Yi, Liang and Wang, Shuo and Wang, Zhicai and Zhu, Beier and Zhang, Hanwang},
  booktitle={{ICLR}},
  pages = {81235--81256},
  year={2026}
}
